%% file: main.tex
\documentclass[10pt,twocolumn,letterpaper]{article}

\usepackage[pagenumbers]{cvpr} 


\definecolor{cvprblue}{rgb}{0.21,0.49,0.74}
\usepackage[pagebackref,breaklinks,colorlinks,allcolors=cvprblue]{hyperref}
\usepackage{hyperref}
\usepackage{graphicx}
\usepackage{cuted}
\usepackage{caption}
\usepackage{capt-of}
\usepackage{bm}
\usepackage{multirow}
\usepackage[normalem]{ulem}
\useunder{\uline}{\ul}{}

\def\confName{CVPR}
\def\confYear{2027}

\ifdefined\pdfsuppressptexinfo\pdfsuppressptexinfo=-1\fi

\title{
HandLoop: A Vision-in-the-Loop Trajectory World Model for 3D Hand Motion Reconstruction
}
\author{
  Junzhou Chen$^1$,\;
  Yuchen Wang$^1$,\;
  Huajie Shao$^1$,\;
  Gang Zhou$^1$,\\
  Jindong Wang$^1$,\;
  Kaiwen Guo$^2$,\;
  and Teresa Lyu$^2$\\
  \textsuperscript{1}William \& Mary, \;\;
  \textsuperscript{2}Independent Researcher\\
}
\begin{document}
\setlength{\abovedisplayskip}{3pt} 
\setlength{\belowdisplayskip}{3pt} 

\vspace{-10pt}
\twocolumn[{%
    \renewcommand{\twocolumn}[1][]{#1}
    \maketitle
    \begin{center}
        \includegraphics[width=0.95\textwidth]{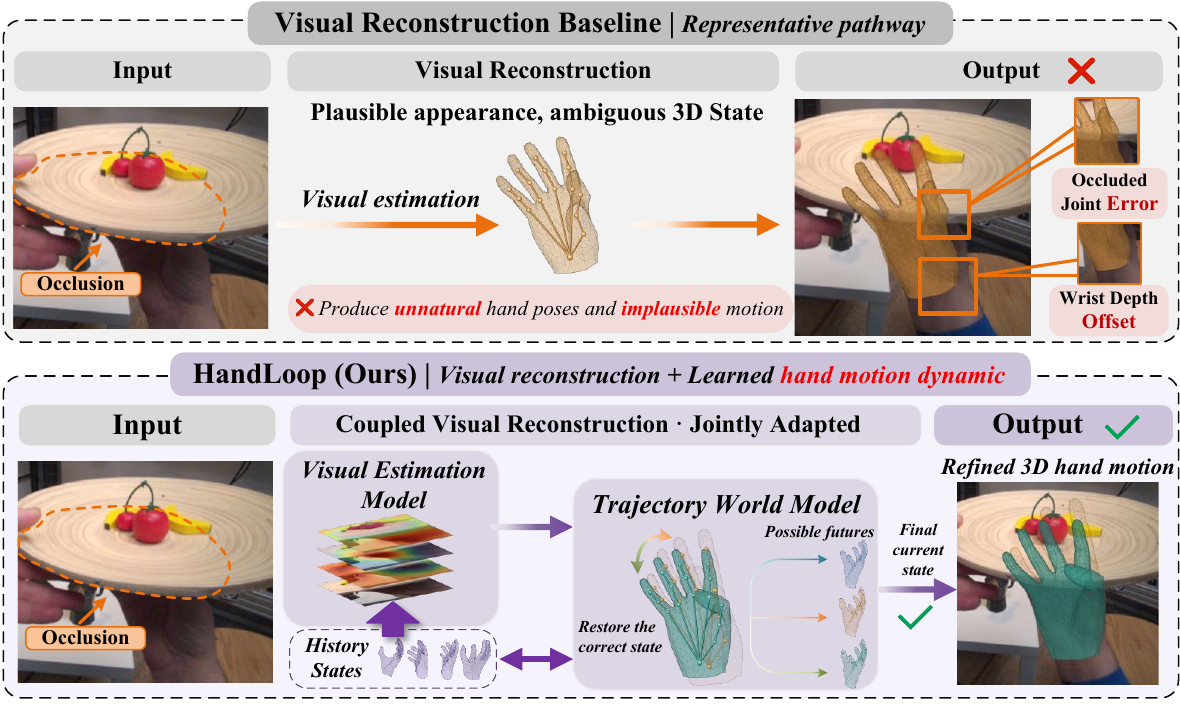}
        \captionof{figure}{\textbf{HandLoop: a vision-in-the-loop trajectory world model for 3D hand motion reconstruction.}
        \textit{Top:} Vision-only methods reconstruct each frame from appearance alone, and misplace occluded joints and the wrist under occlusion and depth ambiguity.
        \textit{Bottom:} HandLoop closes the loop between a visual estimation model and a Trajectory World Model (TWM): TWM restores the current hand state from motion history and predicts its possible futures, and the restored state guides where the image is read again.}
        \label{fig:teaser}
    \end{center}
}]



\input{Sections/0_abstract}    
\input{Sections/1_intro}
\input{Sections/2_related}

\input{Sections/3_method}

\input{Sections/4_experiment}

\input{Sections/5_conclusion}

\section*{LLM Usage Statement}

We used ChatGPT and Claude to polish the manuscript and assist with code generation through iterative suggestions and revisions. 
The authors retain responsibility for the final manuscript, implementation, experimental results, and conclusions.

{
    \small
    \bibliographystyle{Depends/ieeenat_fullname}
    \bibliography{Depends/reference}
}


\end{document}

%% file: Sections/0_abstract.tex
\begin{abstract}
Reconstructing 3D hand motion from RGB videos is fundamental to turning human demonstrations into data for robot learning.
While recent methods recover plausible hand shapes, they lack knowledge of how hands move, and thus misplace the hand under occlusion and depth ambiguity.
Existing motion priors only restore poses after visual estimation; they neither revisit the image nor predict future motion.
To address these limitations, we propose HandLoop, a framework that places vision in the loop of a hand trajectory world model.
Specifically, we first develop an effective Trajectory World Model (TWM) that captures the kinematic structure and temporal evolution of hand motion.
Pretrained on hand trajectories from nine datasets without any images, TWM restores the current hand state and predicts multimodal future trajectories.
To bring vision into the loop, we further introduce a trajectory feedback module.
It feeds the state restored by TWM back to guide the next image query, and the retrieved evidence in turn corrects the state for the next restoration.
Repeated within each frame and across frames, this loop yields hand motion that is consistent with hand dynamics and faithful to the image.
Extensive experiments on three datasets, spanning egocentric and third-person views, show that HandLoop achieves state-of-the-art performance on all three benchmarks.
Code and models are available on our \href{https://junzhouchen.com/HandLoop/}{project page}.

\vspace{-10pt}
\end{abstract}

%% file: Sections/1_intro.tex
\section{Introduction}
\label{sec:intro}

Reconstructing 3D hand motion from RGB videos is fundamental to augmented reality, human--computer interaction, and robot learning~\citep{han2022umetrack,qin2023anyteleop,wang2024dexcap,kaifosh2025generic,lee2021visual,lu2026hand}.
In robot learning, human hand motion is a primary source of dexterous manipulation data.
The reconstructed hand states are retargeted to robot hands as demonstration data~\citep{wang2024dexcap,xu2025dexumi}, or directly drive them in teleoperation~\citep{qin2023anyteleop}.
As a result, errors in hand reconstruction propagate directly to robot motion.

To address this issue, recent vision-based methods have made remarkable progress.
Image-based methods~\citep{pavlakos2024reconstructing,potamias2025wilor,dong2024hamba,si2026anyhand} regress hand meshes from single frames, and video-based methods~\citep{zhang2025hawor,yu2025dyn,zeng2026stablehand,xu2026handflow} further exploit temporal context.
However, these methods infer hand states from image appearance, which becomes unreliable under occlusion and depth ambiguity.
Consequently, they recover the articulated shape of the hand far more reliably than its position.
To restore such unreliable estimates, another line of work learns motion priors from hand pose sequences~\citep{baradel2022posebert,duran2024hmp,zhang2025diffusion,ismayilzada2026pad}.
Although these priors improve motion plausibility, they remain limited for two reasons. 
First, they model which motions are plausible rather than how the hand state evolves, and thus do not predict future motion.
Second, they restore estimates in pose space, detached from the image evidence that the estimates must explain.
The pipeline thus remains open-loop: motion knowledge never informs how the image is read, and the image never verifies what the prior restores.

Overcoming these limitations requires a model of how the hand state evolves.
Fortunately, hand motion is highly structured.
The wrist, palm, and fingers are coupled through the kinematic tree and evolve continuously over time.
When part of the hand is hard to observe, the remaining joints and the recent motion still indicate where it is.
World models~\citep{ha2018world,hafner2025mastering,assran2025v} learn exactly such regularities, i.e., how states evolve over time.
In particular, trajectory world models~\citep{yin2025trajectory,wang2026westworld} learn invariant dynamics directly from low-dimensional state trajectories, without any visual observation.
A motion prior knows what hand motion looks like; a world model knows what the hand does next.
Such a model enables what classical state estimation has long relied on: a closed loop in which a dynamics model and the observations compensate for each other's errors~\citep{kalman1960new}.
Motivated by this, we argue that hand reconstruction should close the loop between hand motion dynamics and image evidence.
Thus, the research question is: \textit{How can we close the loop between hand motion dynamics learned from trajectories and the evidence in images, so that each corrects the other?}

In this work, we propose HandLoop, a framework that answers this question by placing vision in the loop of a trajectory world model, as shown in Fig.~\ref{fig:teaser}.
The \textbf{core idea} is to let hand motion dynamics and image evidence correct each other in a closed loop.
Developing such a framework poses two key challenges: 
\textbf{i)} how to learn hand motion dynamics that capture both the kinematic structure across joints and their temporal evolution, 
and \textbf{ii) }how to bring vision into the loop, so that the learned dynamics and image evidence correct each other without one overriding the other.

To address the first challenge, we develop a Trajectory World Model (TWM) that represents each hand state as joint tokens.
TWM alternates attention across joints with causal modeling over time, capturing both the structure and the evolution of hand motion.
Pretrained on hand trajectories from nine datasets~\citep{zhan2024oakink2,banerjee2025hot3d,han2022umetrack,chao2021dexycb,fan2023arctic,moon2020interhand2,liu2024taco,fu2025gigahands,hampali2020honnotate} without any images, TWM learns to restore the current hand state and predict multimodal future trajectories.
Unlike motion priors that only restore, TWM also predicts what the hand does next.
For the second challenge, we introduce a trajectory feedback module.
It feeds the state restored by TWM back to the image: it queries the image around the projected joints of this state and corrects the state with the queried evidence.
TWM then restores the corrected state, and the loop repeats within each frame and across frames.
Each step thus starts from the output of the other: a better state places the visual query more accurately, and better evidence gives TWM a better state to restore.
We then adapt the whole framework jointly on RGB videos.
This joint adaptation is effective because the pretrained TWM already knows how hands move.

We evaluate HandLoop on three benchmarks, ARCTIC~\citep{fan2023arctic}, HO-3D~\citep{hampali2020honnotate}, and HOT3D~\citep{banerjee2025hot3d}, covering egocentric and third-person views.
Extensive experiments show that HandLoop achieves the lowest camera-space error on all three benchmarks.
Specifically, built on a state-of-the-art visual estimation model~\citep{zhang2025hawor}, HandLoop reduces the MPJPE of this model by 44--54\% and its acceleration error by up to 46\%. 
It also outperforms the best prior method on each benchmark by 11--26\% in MPJPE. 
Finally, we deploy HandLoop on a real robot, where it supports real-time teleoperation from smart glasses. 

\begin{figure*}[t!]
    \centering
    \includegraphics[width=0.95\textwidth]{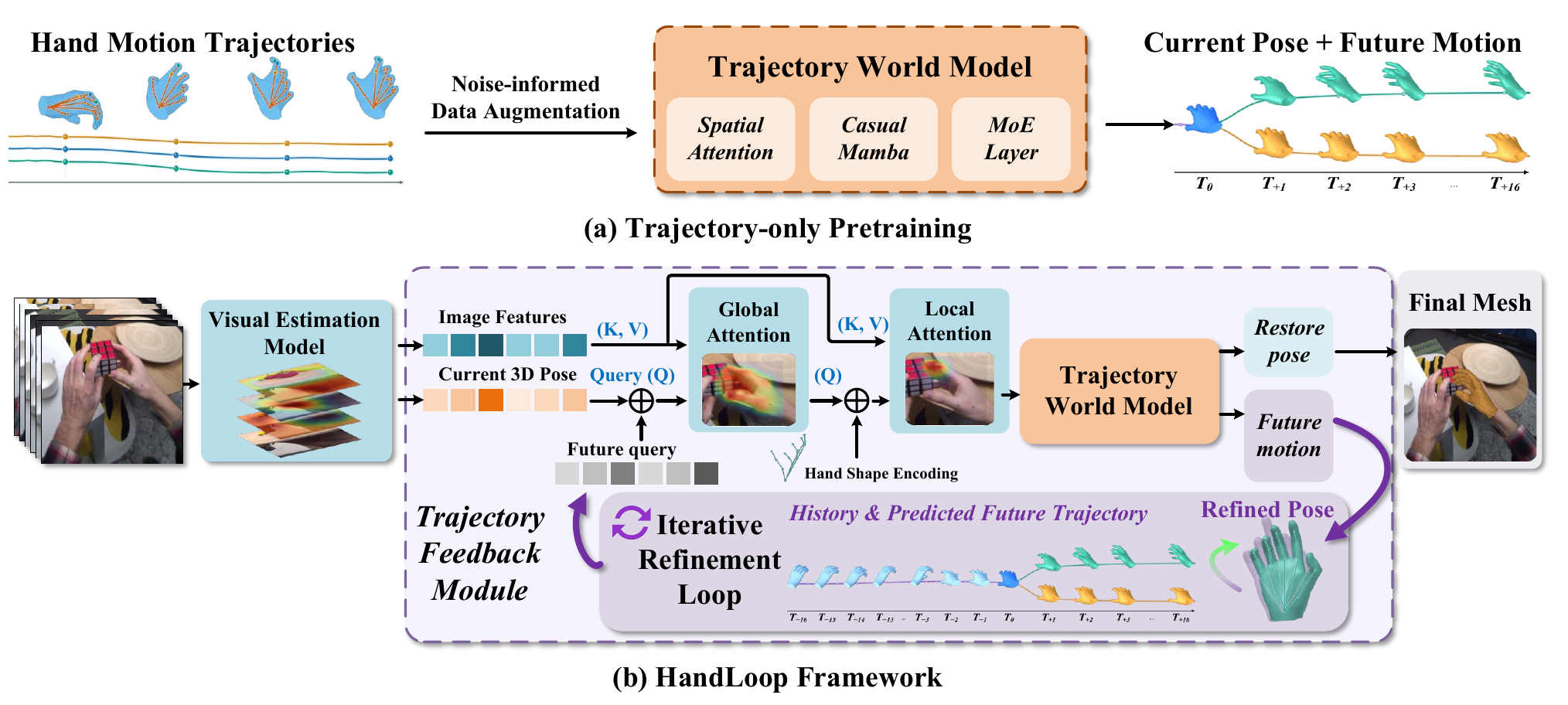}
    \vspace{-5pt}
    \caption{\textbf{Overview of the HandLoop framework.}
    \textbf{(a)} In Stage~I, TWM is pretrained on hand trajectories alone to restore the current state and predict future motion. 
    \textbf{(b)} In Stage~II, all components are jointly adapted on RGB videos. 
    For each frame, the trajectory feedback module queries image features around the projected joints of the current state, and TWM restores the resulting candidate with the motion history. 
    The restored state is fed back for the next round, which closes the loop.
    }

    \label{fig:pipeline}
\end{figure*}

Our contributions include: 
1) We propose HandLoop, to the best of our knowledge the first framework that places vision in the loop of a trajectory world model for 3D hand reconstruction. 
2) We develop a TWM that learns hand motion dynamics from trajectories to restore the current hand state and predict multimodal future trajectories, and a trajectory feedback module that closes the loop between TWM and image evidence through state-guided visual queries.
3) Extensive experiments on three benchmarks show that HandLoop achieves the lowest camera-space error, outperforming the best prior method on each benchmark by 11--26\%, and a real-robot deployment shows that it supports real-time teleoperation.

%% file: Sections/2_related.tex
\section{Related Work}
\label{sec:related}

\paragraph{3D Hand Reconstruction from RGB.}
Recent works have made significant progress in reconstructing 3D hands from RGB inputs.
Image-based methods~\citep{lin2021end,lin2021mesh,park2022handoccnet,pavlakos2024reconstructing,dong2024hamba,si2026anyhand,millerdurai2026egoforce} regress hand meshes from single frames, and several of them re-sample image features around the projected mesh or joints~\citep{potamias2025wilor,ren2023decoupled,lin2026geohand}.
Video-based methods~\citep{zhang2025hawor,yu2025dyn,ye2025whole,zeng2026stablehand,xu2026handflow,wang2026surprising} further exploit temporal context to recover continuous motion.
Despite their strong performance, these methods infer hand states from image appearance.
Their estimates therefore remain unreliable under occlusion and depth ambiguity, where the image itself is uninformative.
In contrast, HandLoop resolves such cases with hand motion dynamics learned from trajectories, and lets these dynamics guide where the image is read again.

\vspace{-8pt}
\paragraph{Hand Motion Priors.}
Another line of work learns motion priors from hand pose sequences to restore estimates degraded by occlusion or noise, through latent-space fitting~\citep{duran2024hmp}, masked denoising~\citep{baradel2022posebert}, or physics-aware diffusion~\citep{zhang2025diffusion,ismayilzada2026pad}.
Although these priors improve motion plausibility, they remain limited in two aspects.
First, they are designed to restore observed motion and do not predict how the hand moves next.
Second, they operate in pose space, so the restored state never returns to the image for verification.
In contrast, HandLoop learns a trajectory world model that both restores the current state and predicts future trajectories.
Moreover, it closes the loop: the restored state is fed back to guide the query of image evidence, which in turn corrects the state.

\vspace{-8pt}
\paragraph{World Models.}
World models~\citep{ha2018world,hafner2025mastering,huang2026pointworld,huang2026cross} learn how observations or states evolve to support prediction and decision-making.
Vision-based world models learn such dynamics through video generation~\citep{bruce2024genie}, latent dynamics~\citep{hafner2025mastering}, or representation prediction~\citep{assran2025v}, but they do not provide the structured hand state required by reconstruction.
Trajectory world models~\citep{yin2025trajectory,wang2026westworld,lei2026world} instead learn dynamics directly from low-dimensional state trajectories.
Nevertheless, these models are developed for robot dynamics or generic rigid motion, without interacting with image evidence.
Unlike these works, we focus on 3D hand reconstruction from RGB videos.
Building on a trajectory world model, HandLoop places vision in its loop, so that hand motion dynamics and image evidence correct each other.

%% file: Sections/3_method.tex
\section{Preliminaries}
\label{sec:prelim}

\noindent\textbf{Notations.} 
Following MANO~\citep{romero2022embodied}, we represent the hand state at frame $t$ as
\begin{equation}
\bm{S}_t = \big(\bm{p}_t, \bm{R}_{t,0}, \dots, \bm{R}_{t,15}\big) \in \mathbb{R}^3 \times SO(3)^{16},
\label{eq:state}
\end{equation}
where $\bm{p}_t$ denotes the wrist position, $\bm{R}_{t,0}$ is the root orientation, and $\bm{R}_{t,j}$ ($j=1,\dots,15$) is the local rotation of the $j$-th finger joint in its parent frame.
As the network input, each state is vectorized as $\bm{s}_t = [\bm{p}_t, \rho(\bm{R}_{t,0}), \dots, \rho(\bm{R}_{t,15})] \in \mathbb{R}^{99}$, where $\rho(\cdot)$ is the continuous 6D rotation representation~\citep{zhou2019continuity}.
The hand shape $\bm{\beta} \in \mathbb{R}^{10}$ is kept separately and used to decode joints and meshes.
A hand trajectory is a sequence of states $\bm{S}_{1:T}$.
The full list of notations is provided in the supplementary material.

\vspace{5pt}

\noindent\textbf{Problem Statement.}
Given an RGB video $\{\bm{I}_t\}_{t=1}^{T}$ with camera intrinsics $\{\bm{K}_t\}_{t=1}^{T}$, the goal of this work is to reconstruct the 3D hand state $\bm{S}_t$ at every frame.
Specifically, at frame $t$, given the image $\bm{I}_t$ and the history $\mathcal{H}_t = \{\hat{\bm{S}}_{t'}\}_{t'<t}$ of previously reconstructed states, our objective is to estimate the current state $\hat{\bm{S}}_t$.
In addition, we predict the future states $\bm{S}_{t+\tau_1}, \dots, \bm{S}_{t+\tau_N}$ at $N$ query times, which supports downstream applications such as teleoperation.

\section{Method}
\label{sec:method}


To reconstruct accurate and stable 3D hand motion, we propose HandLoop, a framework that places vision in the loop of a trajectory world model.
As shown in Fig.~\ref{fig:pipeline}, HandLoop consists of two core components: a TWM and a trajectory feedback module. 
The core idea is to let the two correct each other: TWM restores what the image leaves ambiguous, and the restored state guides where the image is queried next.
In Fig.~\ref{fig:pipeline}(a), TWM is pretrained on hand trajectories alone to restore the current state and predict future motion (Sec.~\ref{sec:twm}). 
In Fig.~\ref{fig:pipeline}(b), given the frame $\bm{I}_t$, a visual estimation model, instantiated with HaWoR~\citep{zhang2025hawor}, first provides an initial state $\bm{Z}_t$, image features $\bm{F}_t$, and a predicted shape $\hat{\bm{\beta}}_t$. 
The trajectory feedback module then queries $\bm{F}_t$ with the current state through global and local attention and proposes a candidate (Sec.~\ref{sec:feedback}). 
TWM restores this candidate with the history $\mathcal{H}_t$, and the restored state returns as the next query, which closes the loop within each frame and across frames (Sec.~\ref{sec:loop}). 
Sec.~\ref{sec:objective} presents the two training stages. 

\subsection{Trajectory World Model}
\label{sec:twm}

\noindent\textbf{Motivation.}
The loop first requires a model that knows how hands move.
Hand motion is highly structured: the joints are coupled through the kinematic tree, and each joint moves continuously over time.
Our key insight is that these regularities belong to the hand itself and are independent of image appearance.
They can therefore be learned from hand trajectories alone, regardless of camera or viewpoint. 
This insight motivates us to develop a trajectory world model that learns hand motion dynamics from trajectories, and then both restores the current state and predicts future motion.

\noindent\textbf{Structured trajectory encoding.}
To capture both the kinematic structure and the temporal evolution, we encode each hand state as 16 joint tokens.
The root token encodes the wrist position and the root orientation, and the other tokens encode the local finger rotations.
Each token is augmented with embeddings of its joint identity, its relations in the kinematic tree, and the physical time.
The hand shape and the handedness serve as shared conditions.
To remove the dependence on global placement, all states are expressed in a wrist reference frame defined by the previous final state.
The input of TWM is the context $\mathcal{X}_t = (\mathcal{H}_t, \bm{Z}_t, \bm{C}_t)$, which contains the history, the initial state, and the candidate $\bm{C}_t$ to be restored.
The tokens of the current frame keep $\bm{Z}_t$ and $\bm{C}_t$ in separate slots, so the original visual estimate is always preserved.
TWM stacks six blocks, each alternating three operations: i) spatial attention across the joints of a frame, ii) a causal Mamba layer~\citep{gu2023mamba} along the timeline of each joint, and iii) a dense mixture of four experts with input-conditioned weights.
This decomposition into structure and time follows WestWorld~\citep{wang2026westworld}, and allows local observations to inform the whole hand.

\noindent\textbf{Current-state restoration.}
Given the encoded context, TWM restores the current state by predicting increments relative to the candidate.
Omitting the frame index, the restored state is computed as
\begin{equation}
\hat{\bm{p}} = \bm{p}_{C} + \delta\bm{p}, \qquad
\hat{\bm{R}}_{j} = \exp\!\big([\delta\bm{\omega}_j]_{\times}\big)\,\bm{R}_{C,j},
\label{eq:restore}
\end{equation}
where $\bm{p}_{C}$ and $\bm{R}_{C,j}$ denote the wrist position and the $j$-th rotation of the candidate.
$\delta\bm{p}$ and $\delta\bm{\omega}_j$ are the predicted translation and tangent-space rotation increments, and $[\cdot]_{\times}$ maps a vector to a skew-symmetric matrix.
This residual design makes preserving an accurate candidate the default behavior.
In addition, TWM outputs the uncertainty of the restored state: a standard deviation $\bm{\sigma}$ for the translation and a concentration $\kappa_j$ for each rotation.
They parameterize a Gaussian over the translation and matrix Fisher distributions over the rotations, which together form the state distribution $q_\theta(\bm{S}\mid\mathcal{X})$.
The detailed form of this distribution is provided in the supplementary material. 

\noindent\textbf{Multimodal future prediction.}
The same current state admits multiple plausible continuations.
To capture this ambiguity, TWM predicts $M$ future trajectories, each associated with a mode $m$ and a probability $\pi_m$.
For each mode, a decoder takes the current features, a mode embedding, and the query times $\tau_1 < \dots < \tau_N$ as input.
It outputs the translational velocities $\bm{v}_{m,i}$ and the angular velocities $\bm{\omega}_{m,i,j}$ of the hand.
Each mode starts from the restored state and integrates the velocities over time:
\begin{equation}
\begin{aligned}
\hat{\bm{p}}^{m}_{t+\tau_i} &= \hat{\bm{p}}_{t} + \textstyle\sum_{r=1}^{i} \bm{v}_{m,r}\,\Delta\tau_r, \\
\hat{\bm{R}}^{m}_{t+\tau_i,j} &= \exp\!\big([\bm{\omega}_{m,i,j}\,\Delta\tau_i]_{\times}\big)\,\hat{\bm{R}}^{m}_{t+\tau_{i-1},j},
\end{aligned}
\label{eq:future}
\end{equation}
where $\Delta\tau_i = \tau_i - \tau_{i-1}$ with $\tau_0 = 0$, and $\hat{\bm{R}}^{m}_{t,j} = \hat{\bm{R}}_{t,j}$.
Let $\bm{Y}_t = (\bm{S}_{t+\tau_1}, \dots, \bm{S}_{t+\tau_N})$ denote the future trajectory.
The $M$ modes form a trajectory mixture
\begin{equation}
p_\theta\big(\bm{Y}_t \mid \mathcal{X}_t\big) = \textstyle\sum_{m=1}^{M} \pi_m \prod_{i=1}^{N} q_{m,i}\big(\bm{S}_{t+\tau_i} \mid \mathcal{X}_t\big),
\label{eq:mixture}
\end{equation}
where $q_{m,i}$ is the state distribution of mode $m$ at time $\tau_i$, with the same form as $q_\theta$.
Since every mode starts from the restored state, restoration and prediction share one representation and stay consistent with each other.

\subsection{Trajectory Feedback Module}
\label{sec:feedback}

\noindent\textbf{Motivation.}
TWM operates on hand states and never observes the image.
On its own, TWM moves an estimate toward plausible motion, but it cannot distinguish a plausible state from the observed one.
Meanwhile, the image features still contain local evidence around each joint, which a misplaced estimate fails to read.
Our key insight is that the restored state indicates where to look in the image.
This insight motivates us to introduce a trajectory feedback module.
It feeds the state restored by TWM back to the image, reads the evidence that this state points to, and turns the evidence into a correction of the state.

\noindent\textbf{State-guided visual queries.}
Let $\bm{S}_t^{(k)}$ denote the input state at refinement round $k$.
We decode its 16 joints with the predicted shape and project them onto the feature map: 
\begin{equation}
\bm{u}_{t,j}^{(k)} = \mathcal{A}_t\Big(\Pi\big(\bm{K}_t\, J_j(\bm{S}_t^{(k)}, \hat{\bm{\beta}}_t)\big)\Big),
\label{eq:project}
\end{equation}
where $J_j(\cdot)$ returns the 3D position of the $j$-th joint in the camera frame, and $\Pi(\cdot)$ is the perspective projection.
$\mathcal{A}_t$ maps image coordinates to the feature map through cropping, resizing, and mirroring.
Each joint is assigned a query $\bm{h}_j^{(k)}$ that encodes the initial state, the current state, and the projected location.
The query first attends to the history and the global image features to retain the whole-hand context.
It then gathers local evidence around its projection with a spatially biased attention:
\begin{equation}
\alpha_{jn}^{(k)} = \operatorname{softmax}_{n}\!\left(\frac{(\bm{h}_j^{(k)})^{\top}\bm{g}_n}{\sqrt{d}} - \frac{\big\|\bm{u}_{t,j}^{(k)} - \bm{c}_n\big\|_2^2}{2s^2}\right),
\label{eq:attention}
\end{equation}
where $\bm{g}_n$ and $\bm{c}_n$ are the key and the center of the $n$-th image patch.
$d$ is the per-head dimension, and $s$ controls the scale of the spatial bias.
The distance term focuses each query on the region indicated by the current state, while the content term selects the relevant features within it.

\noindent\textbf{Visual correction.}
The module converts the gathered evidence into a visual residual $\Delta\bm{V}_t^{(k)}$, which contains translation and rotation increments.
Applying this residual to the current state gives the candidate
\begin{equation}
\bm{C}_t^{(k)} = \bm{S}_t^{(k)} \oplus \Delta\bm{V}_t^{(k)},
\label{eq:candidate}
\end{equation}
where $\oplus$ adds the translation increment and left-multiplies the rotation increments.
The candidate is the state that the image evidence supports, and TWM then restores it. 

\subsection{Closing the Loop}
\label{sec:loop}

\noindent\textbf{Within each frame.}
One round of the loop consists of a visual correction by the trajectory feedback module in Eq.~\eqref{eq:candidate}, followed by a trajectory restoration by TWM:
\begin{equation}
\hat{\bm{S}}_t^{(k)} = \mathrm{TWM}_\theta\big(\mathcal{H}_t, \bm{Z}_t, \bm{C}_t^{(k)}\big), \qquad
\bm{S}_t^{(k+1)} = \hat{\bm{S}}_t^{(k)},
\label{eq:round}
\end{equation}
where $\mathrm{TWM}_\theta$ returns the restored state in Eq.~\eqref{eq:restore}.
The first round starts from the initial state $\bm{Z}_t$, with any missing component filled from the previous final state.
In this loop, each step starts from the output of the other.
The visual correction starts from a state that already follows hand motion dynamics, so its queries land where the restored hand actually is.
The restoration starts from a candidate that already agrees with the image, so TWM resolves what the image leaves ambiguous.
We run $K$ rounds with shared parameters and take $\hat{\bm{S}}_t = \hat{\bm{S}}_t^{(K)}$ as the final state.

\noindent\textbf{Across frames.}
After the last round, the final state $\hat{\bm{S}}_t$ is appended to the history, which conditions both the visual queries and TWM at the next frame.
Its uncertainty $(\bm{\sigma}_t, \kappa_{t,0:15})$ is stored with the state and tells the next visual query how reliable the history is.
The future predictions are separate outputs and never enter the history.
As a result, the reconstructed motion stays consistent with hand motion dynamics and faithful to the image evidence.

\input{Tables/main_results}

\subsection{Objective Function}
\label{sec:objective}

We train HandLoop in two stages: Stage~I teaches TWM how hands move, and Stage~II closes the loop. 

\noindent\textbf{Stage I: trajectory-only pretraining.}
We pretrain TWM on hand trajectories alone, where the past and current states are corrupted and partially masked to simulate unreliable visual estimates.
Some inputs are kept clean, so that accurate states are preserved rather than altered.
TWM learns to restore the clean state $\bm{S}_t$ and predict the future $\bm{Y}_t$ by minimizing geometric errors and the likelihood terms $-\log q_\theta(\bm{S}_t \mid \mathcal{X}_t)$ and $-\log p_\theta(\bm{Y}_t \mid \mathcal{X}_t)$.

\noindent\textbf{Stage II: visual-motion adaptation.}
We then jointly adapt all three components on RGB videos with ground-truth states.
Since TWM already knows how hands move, this stage only aligns its knowledge with real visual estimates.
Each clip is processed in temporal order, so the framework learns from histories formed by its own final states.
The supervision covers the initial wrist position, the joints of the final state, and its likelihood in the last round.
To retain the motion knowledge of Stage~I, we interleave one trajectory-replay update with every three RGB updates.
A short warm-up trains only the trajectory feedback module before all components are tuned jointly.
The loss terms and their weights are provided in the supplementary material.

At inference, each frame takes one pass of the visual estimation model, followed by $K$ rounds of the loop. 

%% file: Tables/main_results.tex
\begin{table*}[t]
\centering
\small
\renewcommand{\arraystretch}{1.12}
\setlength{\tabcolsep}{3pt}

\caption{\textbf{3D hand reconstruction across viewpoints and hand--object interactions.}
Comparison on ARCTIC~\cite{fan2023arctic}, HO-3D~\cite{hampali2020honnotate}, and HOT3D~\cite{banerjee2025hot3d}.
HandLoop improves absolute hand localization, articulated geometry, and motion accuracy across egocentric and third-person views.
Distances are in mm, F5 in \%, and acceleration error in $\mathrm{m/s^2}$.}

\label{tab:main_comparison}

\resizebox{\textwidth}{!}{%
\begin{tabular}{cccccccccccccccc}
\hline
\multirow{2}{*}{Method}                                  & \multicolumn{5}{c}{\textbf{ARCTIC~\cite{fan2023arctic}}}                                                                                                                      & \multicolumn{5}{c}{\textbf{HO-3D~\cite{hampali2020honnotate}}}                                                                                                                       & \multicolumn{5}{c}{\textbf{HOT3D~\cite{banerjee2025hot3d}}}                                                                                                     \\ \cline{2-16} 
                                                         & \textbf{MPJPE$\downarrow$} & \textbf{PA-J$\downarrow$} & \textbf{PA-V$\downarrow$} & \textbf{F5$\uparrow$} & \multicolumn{1}{c|}{\textbf{Acc.$\downarrow$}} & \textbf{MPJPE$\downarrow$} & \textbf{PA-J$\downarrow$} & \textbf{PA-V$\downarrow$} & \textbf{F5$\uparrow$} & \multicolumn{1}{c|}{\textbf{Acc.$\downarrow$}} & \textbf{MPJPE$\downarrow$} & \textbf{PA-J$\downarrow$} & \textbf{PA-V$\downarrow$} & \textbf{F5$\uparrow$} & \textbf{Acc.$\downarrow$} \\ \hline
ArcticNet-SF \cite{fan2023arctic}       & {\ul 34.11}                & 10.05                     & 9.83                      & 52.75                 & \multicolumn{1}{c|}{5.98}                      & \multicolumn{5}{c|}{--}                                                                                                                                     & \multicolumn{5}{c}{--}                                                                                                                 \\
ArcticNet-LSTM \cite{fan2023arctic}     & 38.10                      & 10.32                     & 10.09                     & 51.53                 & \multicolumn{1}{c|}{5.47}                      & \multicolumn{5}{c|}{--}                                                                                                                                     & \multicolumn{5}{c}{--}                                                                                                                 \\
HaMeR \cite{pavlakos2024reconstructing} & 55.00                      & 9.47                      & 9.08                      & 58.39                 & \multicolumn{1}{c|}{5.92}                      & 52.86                      & 7.71                      & 7.87                      & 63.87                 & \multicolumn{1}{c|}{{\ul 5.61}}                & 75.98                      & 9.32                      & 9.07                      & 54.54                 & 33.78                     \\
WiLoR \cite{potamias2025wilor}          & 38.48                      & {\ul 6.32}                & {\ul 6.22}                & {\ul 73.15}           & \multicolumn{1}{c|}{4.88}                      & 53.27                      & 7.53                      & {\ul 7.71}                & 64.46                 & \multicolumn{1}{c|}{6.39}                      & 55.38                      & 6.52                      & 6.28                      & 72.22                 & 9.79                      \\
HaWoR \cite{zhang2025hawor}             & 65.25                      & 8.20                      & 8.00                      & 62.25                 & \multicolumn{1}{c|}{{\ul 2.62}}                & 47.26                      & 8.17                      & 8.10                      & 59.66                 & \multicolumn{1}{c|}{8.81}                      & 40.50                      & 6.83                      & 6.41                      & 72.46                 & 7.32                      \\
AnyHand \cite{si2026anyhand}            & 42.29                      & 6.44                      & 6.31                      & 72.58                 & \multicolumn{1}{c|}{5.17}                      & {\ul 35.55}                & {\ul 7.46}                & 7.65                      & {\ul 64.83}           & \multicolumn{1}{c|}{6.39}                      & 70.18                      & 6.57                      & 6.31                      & 71.77                 & 10.14                     \\
EgoForce \cite{millerdurai2026egoforce} & 69.86                      & 9.74                      & 9.44                      & 56.90                 & \multicolumn{1}{c|}{9.92}                      & 58.73                      & 10.26                     & 10.01                     & 50.17                 & \multicolumn{1}{c|}{20.99}                     & 86.18                      & 8.33                      & 7.94                      & 63.38                 & 39.37                     \\
HandFlow \cite{xu2026handflow}          & 126.36                     & 10.09                     & 9.77                      & 51.74                 & \multicolumn{1}{c|}{4.08}                      & 220.00                     & 8.08                      & 8.20                      & 60.12                 & \multicolumn{1}{c|}{6.06}                      & {\ul 26.06}                & {\ul 4.91}                & \textbf{4.65}             & {\ul 83.87}           & \textbf{3.88}             \\
\textbf{HandLoop (Ours)}                                 & \textbf{30.32}             & \textbf{5.92}             & \textbf{5.83}             & \textbf{75.85}        & \multicolumn{1}{c|}{\textbf{2.56}}             & \textbf{26.34}             & \textbf{7.18}             & \textbf{7.39}             & \textbf{66.22}        & \multicolumn{1}{c|}{\textbf{4.92}}             & \textbf{21.14}             & \textbf{4.87}             & {\ul 4.70}                & \textbf{84.19}        & {\ul 3.94}                      \\ \hline
\end{tabular}
}
\end{table*}

%% file: Sections/4_experiment.tex
\section{Experiments}
\label{sec:experiment}

We conduct extensive experiments to answer the following research questions. 
\textbf{RQ1:} How does HandLoop compare with existing hand reconstruction methods across egocentric and third-person views?
\textbf{RQ2:} In which cases do existing methods fail, and why does HandLoop remain accurate in these cases? 
\textbf{RQ3:} How does each side of the loop, the TWM and the trajectory feedback module, contribute to the reconstruction? 
\textbf{RQ4:} Can HandLoop support real-time teleoperation of a real robot?

\subsection{Experimental Setup}
\label{subsec:exp_setup}

\paragraph{Implementation details.}
We instantiate the visual estimation model of HandLoop with HaWoR~\cite{zhang2025hawor} and train the framework in two stages.
We first pretrain TWM for 20,000 updates using AdamW~\cite{loshchilov2017decoupled} on hand trajectories, without any images, from OakInk2~\cite{zhan2024oakink2}, HOT3D~\cite{banerjee2025hot3d}, UmeTrack~\cite{han2022umetrack}, DexYCB~\cite{chao2021dexycb}, ARCTIC~\cite{fan2023arctic}, InterHand2.6M~\cite{moon2020interhand2}, TACO~\cite{liu2024taco}, GigaHands~\cite{fu2025gigahands}, and HO-3D~\cite{hampali2020honnotate}.
We then jointly adapt HaWoR, the trajectory feedback module, and TWM for 10,500 updates on RGB sequences from ARCTIC, HO-3D, and HOT3D, interleaving three RGB updates with one trajectory-replay update.
We perform two refinement rounds per frame and select checkpoints using a fixed development set.
Detailed architecture, training settings, and offline inference protocols are provided in the supplementary material.

\vspace{-8pt}

\paragraph{Benchmark datasets.}
We evaluate on three complementary benchmarks spanning different viewpoints and hand--object interactions.
ARCTIC~\cite{fan2023arctic} features dexterous bimanual manipulation of articulated objects; we use its egocentric
P2 validation split.
HO-3D~\cite{hampali2020honnotate} provides third-person hand--object sequences with substantial occlusion, allowing us to assess reconstruction beyond egocentric views on its v2 test set.
HOT3D~\cite{banerjee2025hot3d} captures egocentric hand--object interactions with head-mounted cameras, testing reconstruction under simultaneous hand and camera motion;
we use a fixed subset of 27 held-out Aria recordings.
All methods are evaluated on the same frames using common source hand boxes and their native crop preprocessing.

\vspace{-8pt}

\paragraph{Metrics.}

We report camera-space \textbf{MPJPE}, the mean Euclidean distance between predicted and ground-truth 3D joint positions in camera coordinates.
Following standard reconstruction protocols~\cite{zimmermann2019freihand}, we additionally report Procrustes-aligned joint and vertex errors (\textbf{PA-J} and \textbf{PA-V}) and the aligned mesh F-score at 5\,mm (\textbf{F5}).
Temporal reconstruction is evaluated using acceleration error (\textbf{Acc.}).
Distances are reported in millimeters, F5 in percentages, and acceleration error in $\mathrm{m/s^2}$.

\vspace{-8pt}
\paragraph{Baselines.}
We compare with six methods: HaMeR~\citep{pavlakos2024reconstructing}, WiLoR~\citep{potamias2025wilor}, and AnyHand~\citep{si2026anyhand} regress hand meshes from single frames, EgoForce~\citep{millerdurai2026egoforce} estimates camera-space hand pose with forearm guidance (we use its official Kalman-filtered output), HaWoR~\citep{zhang2025hawor} models temporal context, and HandFlow~\citep{xu2026handflow} generates hand motion with flow matching.
On ARCTIC, we add its ArcticNet baselines~\citep{fan2023arctic}.

\begin{figure*}[t!]
    \centering
    \includegraphics[width=0.95\textwidth]{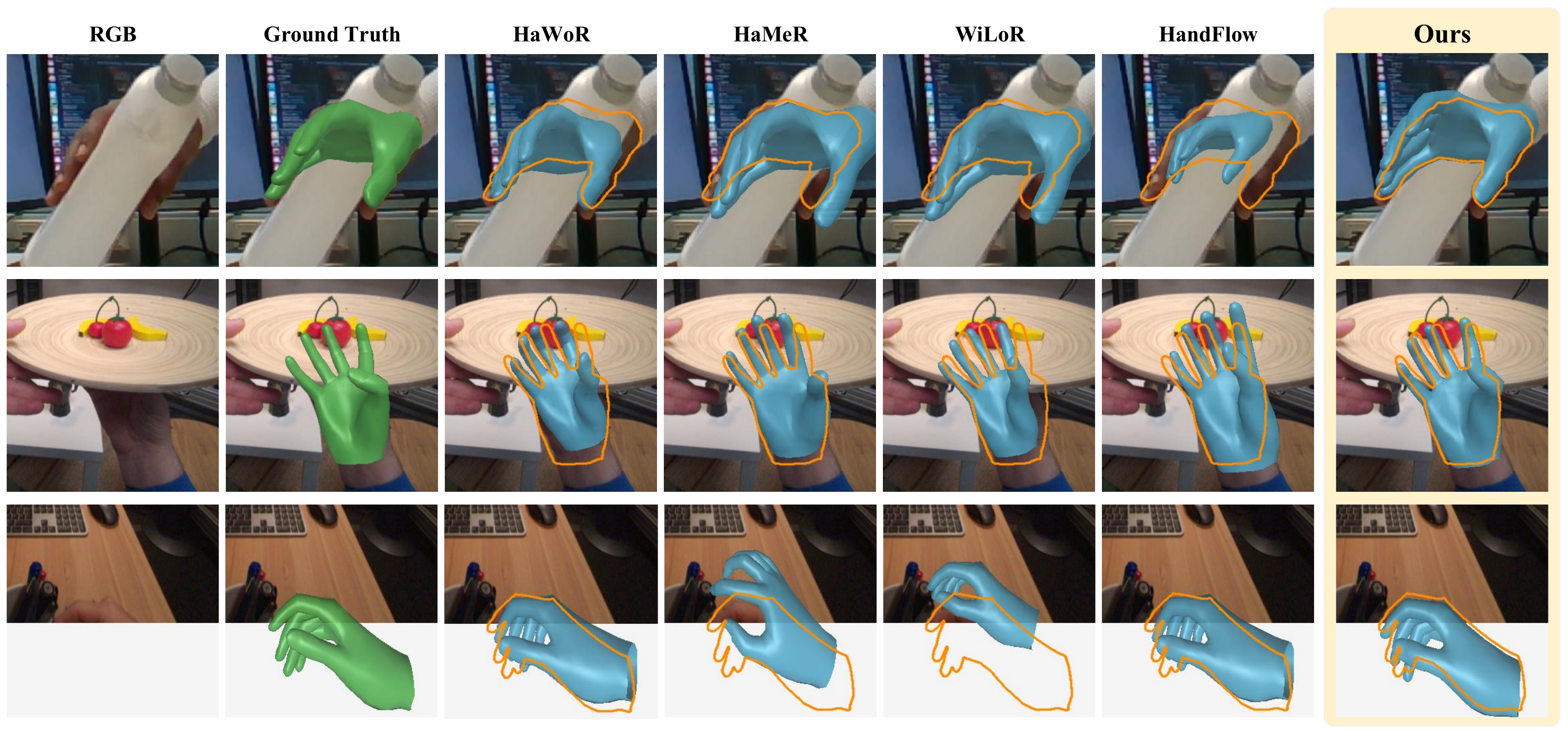}
    \vspace{-0.1in}
    \caption{\textbf{Qualitative comparison across viewpoints and hand--object interactions.} 
    \textcolor{blue}{Blue meshes} denote predictions, \textcolor{green!60!black}{green meshes} denote ground truth, and \textcolor{orange}{orange contours} outline the projected ground-truth meshes.
    Ours better aligns hand placement and finger articulation with the reference across third-person and egocentric views.}
    \label{fig:Qualitative}
    \vspace{-10pt}
\end{figure*}

\begin{figure}[t!]
    \centering
    \includegraphics[width=0.5\textwidth]{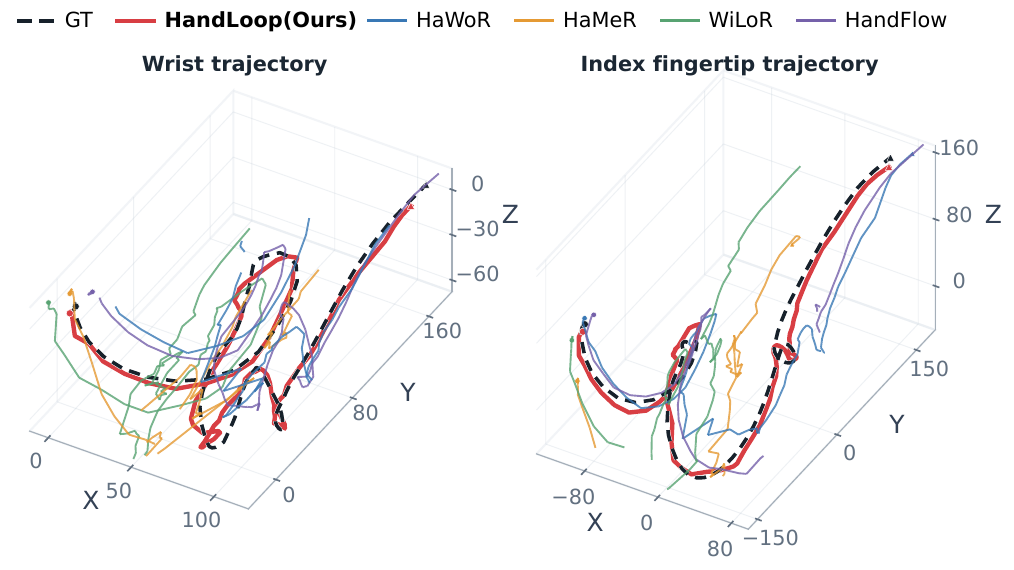}
    \caption{\textbf{Reconstructed wrist and fingertip trajectories} 
    HandLoop closely follows the ground-truth wrist and index-fingertip paths through changes in motion direction, with smaller spatial deviations than the baseline reconstructions in this sequence.
    }
    \label{fig:trajectory}
    \vspace{-10pt}
\end{figure}

\subsection{Main Results}
\label{sec:main_results}

To answer \textbf{RQ1}, we compare HandLoop with image-based methods (HaMeR~\citep{pavlakos2024reconstructing}, WiLoR~\citep{potamias2025wilor}, AnyHand~\citep{si2026anyhand}, and EgoForce~\citep{millerdurai2026egoforce}), video-based methods (HaWoR~\citep{zhang2025hawor} and HandFlow~\citep{xu2026handflow}), and, on ARCTIC~\citep{fan2023arctic}, the benchmark's ArcticNet baselines.
As shown in~\cref{tab:main_comparison}, HandLoop achieves the lowest camera-space error on every benchmark, roughly halving that of HaWoR, on which it is built, while matching or exceeding the strongest baseline in aligned accuracy and temporal stability.

The gaps between methods follow from the evidence each method relies on.
After Procrustes alignment, most methods fall within a narrow range, whereas their camera-space errors are spread far more widely.
Existing methods thus recover the shape of the hand much more reliably than its position.
Image-based methods infer depth from the apparent size of the hand in a single crop, which cannot separate a small, near hand from a large, far one, and they resolve this ambiguity independently in every frame, so their estimates are displaced and temporally unstable.
Temporal modeling alone does not remove the displacement: on ARCTIC, HaWoR is the smoothest baseline yet among the least accurate in placement, since smoothing image features does not resolve where the hand lies along the viewing ray.
Processing the estimates afterwards does not help either: the Kalman filter of EgoForce adds no knowledge of how hands move, so its acceleration error remains the highest, and HandFlow generates a motion window from frozen visual estimates and never checks it against the image again, so its placement stays accurate only on HOT3D~\citep{banerjee2025hot3d}.

HandLoop supplies the two missing pieces together.
TWM restores each estimate from the history of final states, which constrains precisely the component that a single image leaves open.
The restored state then queries the image again, so motion knowledge corrects the placement without overriding what is visible.
Because TWM operates on hand states rather than pixels, this knowledge does not depend on the camera viewpoint: the strongest baseline changes from one benchmark to the next, whereas HandLoop leads on all three.
Its margin is widest on HO-3D~\citep{hampali2020honnotate}, where substantial hand--object occlusion weakens the image evidence and motion knowledge has the most to contribute.
For robot learning, where the recovered wrist trajectory is what the robot follows, placement is the error that matters most.

\subsection{Qualitative Analysis}
\label{sec:qualitative}

To answer \textbf{RQ2}, we first visualize the meshes reconstructed by HandLoop, HaWoR~\citep{zhang2025hawor}, HaMeR~\citep{pavlakos2024reconstructing}, WiLoR~\citep{potamias2025wilor}, and HandFlow~\citep{xu2026handflow} on challenging frames from third-person and egocentric views.
As shown in~\cref{fig:Qualitative}, the baseline meshes are mostly plausible hands that are shifted or mis-scaled relative to the ground-truth outline, which is how a depth error appears in the image plane.
The effect is strongest when little of the hand is visible, because the pixels that determine its scale and position are then missing.
When the hand lies mostly outside the image (row~3), HaMeR and WiLoR place it back inside the visible region; when it is hidden beneath a plate (row~2) or behind the grasped object (row~1), the baselines misjudge its size or position.
HandLoop keeps the hand on the outline in all of these cases, because the final states of preceding frames tell TWM where the hand was and how it was moving before it became hidden, and the trajectory feedback module aligns the restored hand with the pixels that remain visible.

To further examine how these per-frame errors affect the reconstructed motion, we plot the 3D trajectories of the wrist and the index fingertip that each method reconstructs over a HOT3D~\citep{banerjee2025hot3d} sequence.
As shown in~\cref{fig:trajectory}, the baseline trajectories are offset from the ground truth, and the offset changes from frame to frame, so per-frame depth errors turn into jagged 3D paths that the hand never made.
HaMeR and WiLoR decide depth anew from every crop, so the hand jumps back and forth along the viewing ray; HaWoR and HandFlow make it temporally coherent without new evidence, so their paths are smoother but still depart from the ground truth.
In contrast, HandLoop stays on the ground-truth path, because TWM restores every state relative to the previous final state, so the dynamics learned from hand trajectories rule out a jump along the viewing ray.
The trajectory feedback module then queries the image again at the restored joints, which keeps the path on the observed hand.
A method that only smoothed its estimates would lag or overshoot where the hand reverses direction; following these reversals indicates that the current image still determines the state and that TWM does not override it.

\input{Tables/ablation}

\subsection{Ablation Study}
\label{sec:ablation}

The analyses above attribute the gain of HandLoop to motion knowledge and renewed image evidence. 
To answer \textbf{RQ3}, we test this attribution by removing each side of the loop in turn on HOT3D~\citep{banerjee2025hot3d}, as shown in~\cref{tab:component_ablation}.

Without the trajectory feedback module, TWM restores the HaWoR~\citep{zhang2025hawor} estimate from motion history, and the image is not queried again.
This variant recovers most of the temporal stability of the full model and substantially improves placement, confirming that motion history constrains what a single frame leaves ambiguous. 
Its aligned accuracy improves less.
With no path back to the image, TWM can only move an estimate toward plausible motion and cannot distinguish a plausible state from the observed one.

Without TWM, the trajectory feedback module re-reads image features at the projected joints of the current state.
This variant attains slightly better aligned geometry than the first, since sampling features where the joints actually project recovers articulation that the initial readout missed.
Its acceleration error, however, improves only slightly over HaWoR, suggesting that better-placed queries still provide per-frame evidence and do not make the motion consistent.

The full model outperforms both variants on every metric, and its gain over HaWoR is close to the sum of the two individual gains.
The two components therefore correct largely different errors rather than the same error twice: TWM supplies what the current frame does not contain, and the trajectory feedback module supplies what TWM cannot see.
Alternating them further allows each to start from the other's output, so that restoration begins from a candidate already consistent with the image and the next query is made where the restored hand actually is.

\begin{figure}[t!]
    \centering
    \includegraphics[width=0.5\textwidth]{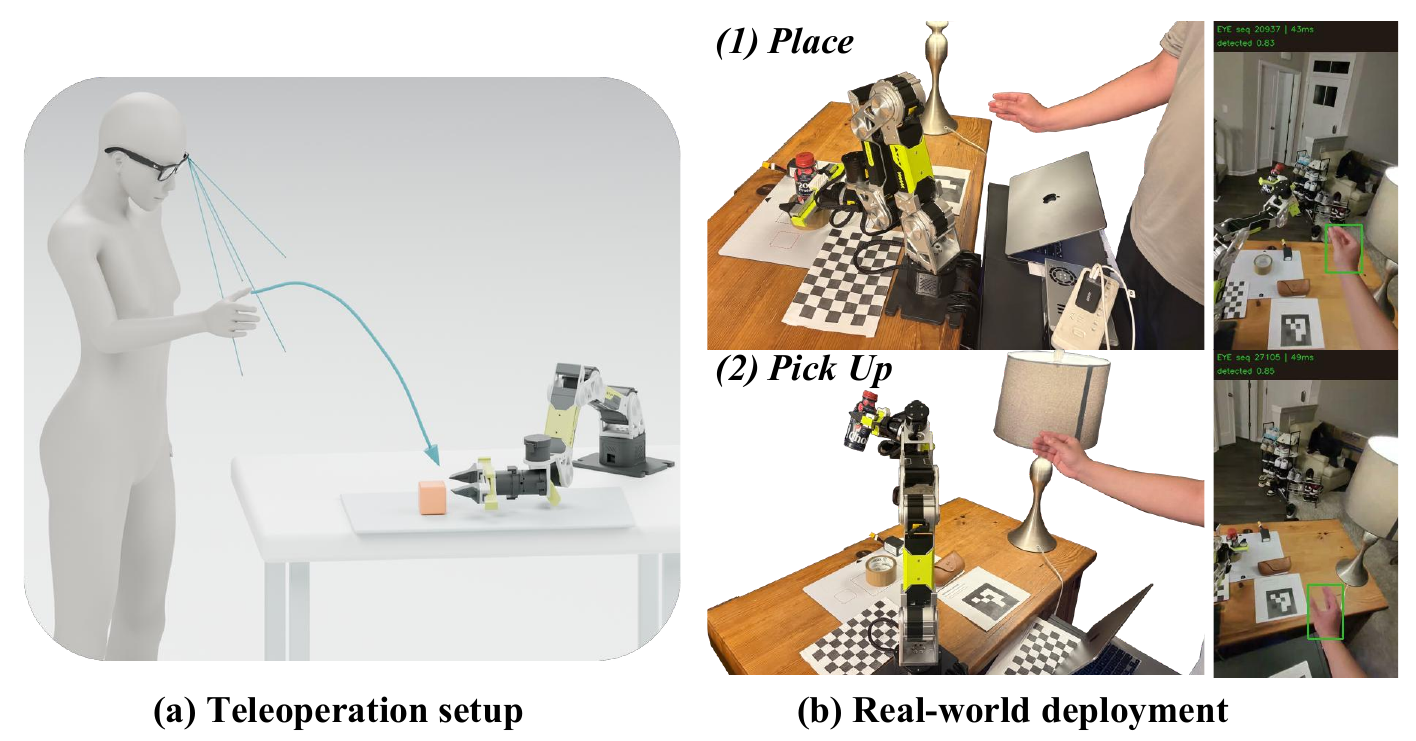}
    \caption{\textbf{Real-world teleoperation.} 
    (a) The operator wears smart glasses, and the hand motion reconstructed by HandLoop drives a robot arm.
    (b) Place and pick-up tasks, with the egocentric views on the right.}
    \label{fig:teleop}
    \vspace{-10pt}
\end{figure}

\subsection{Real-World Teleoperation} 
\label{sec:teleop}

To answer \textbf{RQ4}, we deploy HandLoop in a real-time teleoperation system, as shown in~\cref{fig:teleop}(a).
The operator wears Ray-Ban Meta (Gen~2) smart glasses, whose egocentric RGB stream is the only input.
HandLoop runs online on a single NVIDIA RTX~5090 GPU, at 46 ms per frame, and the reconstructed hand motion directly drives a robot arm with a gripper.
As shown in~\cref{fig:teleop}(b), the operator teleoperates the robot to place and pick up objects.

Teleoperation turns every weakness of hand reconstruction into robot motion.
The robot follows the reconstructed 3D trajectory of the wrist, so a misplaced hand sends the end effector to the wrong location, and a depth estimate that changes from frame to frame makes the arm jitter along the viewing ray.
This is precisely the error pattern of methods that read depth from image appearance (\cref{sec:qualitative}).
Smart glasses sharpen the problem: they view the hand from the head, where it appears small and close to the image boundary (\cref{fig:teleop}(b)) and is easily truncated, as in row~3 of~\cref{fig:Qualitative}.
Smoothing the estimates afterward is not a remedy either, because a filter suppresses jitter only by delaying the command, and the robot then lags behind the operator.
HandLoop avoids these failures because its loop is causal and corrects the state before it is sent to the robot.
TWM restores the state from the history of final states, so the command does not jump in depth and stays on the hand when the hand is truncated.
The trajectory feedback module then queries the current image at the restored joints, so the command follows the operator without the lag of a filter.


%% file: Tables/ablation.tex
\begin{table}[h!]
\centering
\footnotesize
\setlength{\tabcolsep}{2.5pt}
\renewcommand{\arraystretch}{1.1}
\caption{\textbf{Component analysis on HOT3D.}
The TWM-equipped model improves on the visual baseline, and the complete system further improves joint, mesh, and motion reconstruction.
TFM denotes the trajectory feedback module.}
\label{tab:component_ablation}

\resizebox{\columnwidth}{!}{%
\begin{tabular}{cccccc}
\hline
\textbf{Variant}                                        & \textbf{MPJPE$\downarrow$} & \textbf{PA-J$\downarrow$} & \textbf{PA-V$\downarrow$} & \textbf{F5$\uparrow$} & \textbf{Acc.$\downarrow$} \\ \hline
HaWoR (Baseline)~\cite{zhang2025hawor} & 40.50                      & 6.83                      & 6.41                      & 72.46                 & 7.32                      \\
HandLoop w/o TFM                                        & 29.31                      & 5.85                      & 5.58                      & 77.76                 & 4.44                      \\
HandLoop w/o TWM                                        & 30.62                         & 5.70                        & 5.45                        & 78.88                    & 6.38                        \\
\textbf{HandLoop (full)}                                & \textbf{21.14}             & \textbf{4.87}             & \textbf{4.70}             & \textbf{84.19}        & \textbf{3.94}             \\ \hline
\end{tabular}}
\end{table}

%% file: Sections/5_conclusion.tex
\section{Conclusion and Limitation}
\label{sec:conclusion}
In this work, we introduce HandLoop, a framework that places vision in the loop of a trajectory world model for 3D hand motion reconstruction.
HandLoop learns how hands move with a Trajectory World Model and closes the loop with image evidence through a trajectory feedback module.
It achieves the lowest camera-space error on three benchmarks, outperforming the best prior method on each benchmark by 11--26\%, and supports real-time teleoperation of a real robot.
HandLoop currently models the hand alone; in future work, we will extend TWM to the joint trajectories of the hand and the object.